\documentclass[letterpaper]{article} 
\usepackage{aaai2027}  
\usepackage[hyphens]{url}  
\usepackage{graphicx} 
\usepackage{natbib}  
\usepackage{caption} 
\usepackage{algorithm}
\usepackage{algorithmic}
\usepackage{amssymb}

\usepackage{newfloat}
\usepackage{listings}
\DeclareCaptionStyle{ruled}{labelfont=normalfont,labelsep=colon,strut=off} 
\floatstyle{ruled}
\newfloat{listing}{tb}{lst}{}
\floatname{listing}{Listing}

\usepackage{booktabs}

\title{Learning Sample-Specific View Reliability for Multi-View Clustering under View Imbalance}
\author{
    Zhihan Peng\textsuperscript{\rm 1},
    Honglin Liu\textsuperscript{\rm 1},
    Mouxing Yang\textsuperscript{\rm 1},
    Peng Hu\textsuperscript{\rm 2},
    Yunfan Li\textsuperscript{\rm 1,\rm 3}\corresponding,
    Xi Peng\textsuperscript{\rm 2,\rm 3}
}
\affiliations{
    \textsuperscript{\rm 1}College of Computer
Science, Sichuan University, Chengdu, China\\
    \textsuperscript{\rm 2}School of Artificial
Intelligence, Sichuan University, Chengdu, China\\
     \textsuperscript{\rm 3}Tianfu Jincheng Laboratory, Chengdu, China\\
    \{ed.leo.strawberry, TristanLiuHL, yangmouxing, penghu.ml, yunfanli.gm, pengx.gm\}@gmail.com

}

\usepackage{booktabs}
\usepackage{multirow}

\begin{document}

\maketitle

\begin{abstract}
Multi-view clustering commonly assumes that each view provides consistent evidence across all samples. However, even when all views are complete and correctly aligned, the reliability of a view may vary substantially from one sample to another, leading to sample-specific view imbalance. To address this problem, we propose LSVR, a deep multi-view clustering framework that estimates sample-specific view reliability from local neighborhood structures. A neighborhood inconsistent with the other views may reflect either unreliable structure or useful view-specific information. To distinguish these two cases, LSVR evaluates each sample-view neighborhood through i) inter-view verifiability, which measures its support from the remaining views, and ii) intra-view specificity, which characterizes information in the current view that is not captured by the others. These complementary measures jointly determine sample-specific view weights for constructing a fused graph, whose high-confidence neighbors provide structural supervision for refining view-specific representations. Experiments on four synthetically corrupted and three real-world multi-view datasets demonstrate the superior performance of LSVR against eight competing methods. The code is available at https://github.com/XLearning-SCU/2027-AAAI-LSVR.
\end{abstract}


\section{Introduction}
Multi-view clustering (MVC) aims to partition unlabeled data by exploiting the consistency and complementarity among multiple views~\cite{RN447}. With the rapid development of data acquisition technologies, multi-view data have become prevalent in applications such as remote sensing, autonomous driving, recommender systems, and multimedia retrieval~\cite{RN448, RN452, RN453, RN456}. 
Classical MVC methods can be broadly categorized into multi-view subspace learning~\cite{RN459, RN460}, non-negative matrix factorization and decomposition~\cite{RN461, RN462, RN463}, and graph-based consensus learning~\cite{RN464, RN465}. 
Recently, deep multi-view clustering has attracted increasing attention by capturing high-level semantics from individual views while enforcing cross-view agreement in the latent space or cluster assignments~\cite{RN468, RN470, survey}.
For instance, DAMC~\cite{RN473} combines view-specific autoencoders with adversarial learning to align latent representations across views and facilitate consensus clustering.

\begin{figure}[t]
    \centering
    \includegraphics[width=\columnwidth]{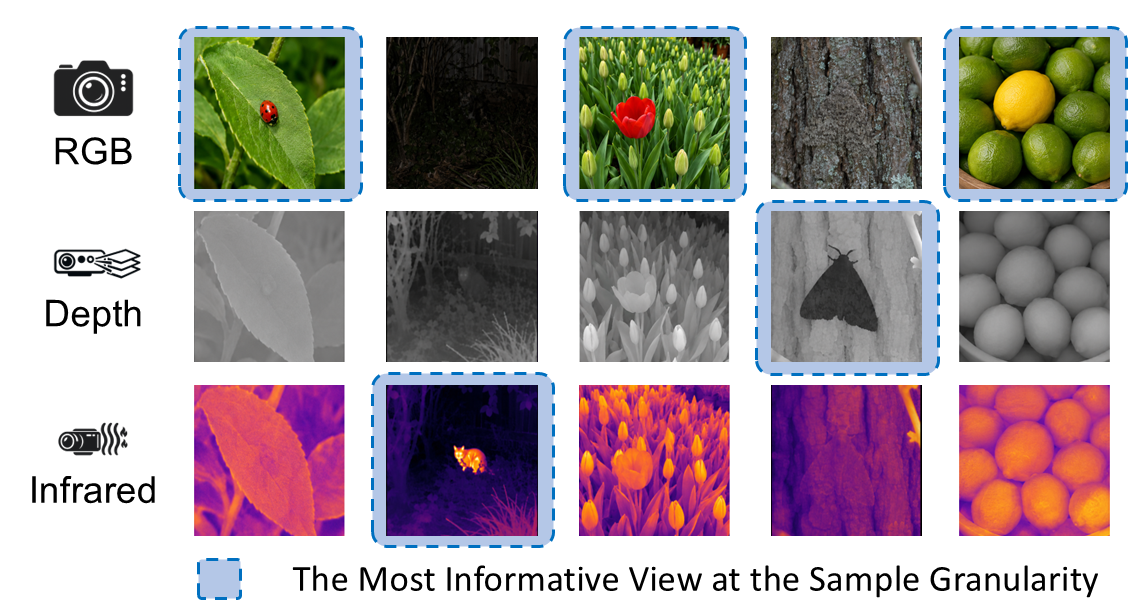}
    \caption{Illustration of sample-specific view imbalance. Commonly, the RGB view contains richer information and is therefore assigned the highest global weight by existing view-level imbalance-aware MVC methods. However, as highlighted by the dashed boxes, the most reliable view may vary across samples under different observation conditions: RGB captures color-rich appearance, infrared reveals heat-emitting targets under poor illumination, and depth provides clearer geometric cues when visual appearance is ambiguous. This observation motivates modeling view reliability at the sample level rather than assigning a globally shared weight to each view.}
    \label{fig:sample_specific_imbalance}
\end{figure}

Though making great progress, most existing methods either enforce shared structures across views or assign each view a globally shared contribution, implicitly treating view reliability as invariant across samples.

As illustrated in Fig.~\ref{fig:sample_specific_imbalance}, RGB generally preserves richer appearance and texture cues and is therefore often more informative than infrared and depth.
Considering such view imbalance, existing view-adaptive fusion methods~\cite{RN463} typically assign a global importance weight to each view, treating view reliability as a view-level property shared across all samples. 
However, this view-level tendency does not necessarily hold for every individual sample. As shown in Fig.~\ref{fig:sample_specific_imbalance}, the infrared view may reveal salient target cues when RGB observations suffer from poor illumination, while the depth may preserve discriminative geometric structures when visual appearance becomes ambiguous. 
Consequently, the most reliable view can vary from one sample to another, giving rise to sample-specific view imbalance. Such sample-specific reliability variations cannot be adequately captured by a global view weight, calling for reliability modeling at the sample level.

To this end, we propose LSVR to characterize view reliability at the sample granularity from neighborhood structures. LSVR assesses the reliability of each sample-view pair from two complementary perspectives, inter-view verifiability and intra-view specificity. To be specific, if the neighborhood identified in one view faithfully reflects the underlying semantics of a sample, the same neighbors should also provide a coherent reconstruction of that sample in the remaining views. We term this criterion \textbf{inter-view verifiability}, which measures the extent to which a neighborhood is supported by the other views. In parallel, if the current view contains discriminative information unavailable in the others, the neighborhoods identified by the remaining views should be less capable of reconstructing the sample in the current view. We term this criterion \textbf{intra-view specificity}, which measures the extent to which the current view preserves structural information not captured by the others. Together, these two criteria help distinguish unreliable neighborhood relations from informative view-specific structures.
Based on these two criteria, LSVR derives reliability weights for individual sample-view pairs and uses them to construct a reliability-aware fused graph. High-confidence neighborhood relations in the fused graph then provide supervision to refine view-specific representations, forming a mutually boosting process between reliability estimation and representation learning. Finally, LSVR applies spectral clustering on this fused graph to obtain the cluster assignments.

To summarize, the major contributions of our work are as follows:

\begin{itemize}
    \item We tackle an important yet less-explored problem in multi-view clustering, i.e., sample-specific view imbalance, which would distort the consensus cluster structure even in complete and fully-aligned multi-view data.
    \item We develop a sample-specific view reliability assessment mechanism based on local neighborhood relations. A reliable sample-specific view is jointly characterized by strong inter-view verifiability, reflecting support from the remaining views, and high intra-view specificity, capturing information unique to the current view.
    \item Extensive experiments on seven benchmark datasets show that LSVR achieves strong performance compared with eight competing multi-view clustering methods. Moreover, LSVR exhibits more stable performance as corruption severity increases, demonstrating its robustness and effectiveness.
\end{itemize}

\section{Related Work}
In this section, we briefly review recent developments in two related topics, namely, imperfect multi-view clustering and view/modality imbalance.

\subsection{Imperfect Multi-View Clustering}

Under the standard complete and aligned setting, MVC seeks to derive a consensus clustering structure from heterogeneous views~\cite{RN471, survey2}. For instance, Co-regularized~\cite{RN481} aligns view-specific clustering hypotheses while preserving their individual structures.
Recently, MVC has been extended to imperfect observation settings~\cite{mvcln, incomplete1, align1}. For incomplete data, Completer~\cite{RN483} combines representation consistency learning with missing-view recovery, employing contrastive learning and bidirectional prediction to learn consistent representations and infer unavailable information. When samples are completely unpaired across views, FUMC~\cite{RN486} establishes latent correspondences through bipartite graph matching and subsequently constructs a consensus graph for clustering.

Existing studies on imperfect multi-view clustering primarily focus on missing views and cross-view misalignment, whereas view imbalance has received comparatively limited attention. Unlike these structural imperfections, which are mainly caused by data acquisition, view imbalance stems from intrinsic differences in the information captured by different views and persists even when all views are complete and correctly aligned. 
More importantly, view reliability may vary across samples, making globally shared view importance insufficient and motivating sample-specific reliability assessment.

\subsection{View/Modality Imbalance}

View or modality imbalance occurs when different views provide unequal discriminative information or local structural evidence, even though all views are available and correctly aligned~\cite{survey,fuscmaf}. 
Moreover, such imbalance can vary across samples, as a view that is informative for one sample may offer only weak or redundant evidence for another.
Existing methods mainly address this imbalance at the view or modality level~\cite{imbalance2, imbalance3}. For instance, in the field of MVC, AMvC~\cite{RN487} learns a global weight for the latent representation of each view through an adaptive fusion layer and combines the weighted representations into a shared embedding. Since the same view weight is applied to all samples, AMvC cannot describe sample-dependent variations in view contribution. In general multimodal learning, OGM-GE~\cite{RN488} monitors the contribution discrepancy between modalities within each mini-batch and modulates their gradients to prevent the stronger modality from dominating optimization. 

Although these methods can rebalance the overall contributions of views or modalities, their adjustments are shared across all samples and thereby fail to capture sample-wise variations in the reliability of each view.
In contrast to such global view rebalancing, we propose LSVR to evaluate the sample-specific view reliability. Based on two directional cross-view neighbor reconstructions, LSVR assigns higher reliability weights to sample-view pairs whose neighborhoods are supported across views while retaining information unique to the current view.

\begin{figure*}[t]
    \centering
    \includegraphics[width=0.95\textwidth]{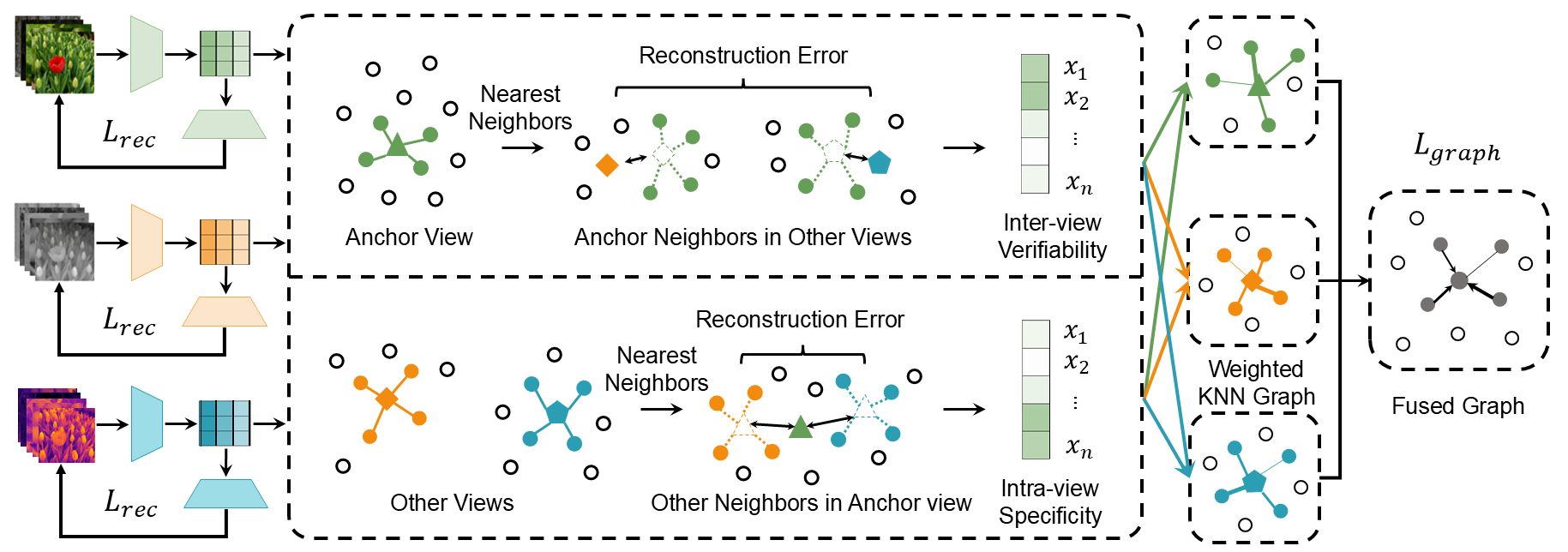}
    \caption{Overview of the proposed LSVR framework. LSVR encodes each view into a view-specific latent space while retaining its intrinsic content through reconstruction. Based on the learned view-specific representations, LSVR estimates the sample-wise view reliability to aggregate the corresponding affinity graphs. The fused graph subsequently offers structural guidance for representation refinement, after which the resulting graph is used to derive cluster assignments via spectral clustering.}
    \label{fig:framework}
\end{figure*}

\section{Method}
In this section, we detail LSVR, a deep multi-view clustering framework designed for sample-specific view imbalance, proceeding through three stages as illustrated in Fig.~\ref{fig:framework}. 
Briefly, LSVR first utilizes view-specific autoencoders to learn latent representations that preserve the intrinsic information of each view. After that, LSVR estimates the sample-specific view reliability and then accordingly integrates the view-specific graphs. The fused graph, in turn, provides reliable structural supervision for refining the view-specific representations. 
Finally, spectral clustering is applied to the ultimate graph to obtain the cluster assignments.

\subsection{View-Specific Representation Learning}

Let $\{\mathbf{X}^{v}\}_{v=1}^{V}$ denote a multi-view dataset with $N$ samples described by $V$ views, where
$\mathbf{X}^{v}\in\mathbb{R}^{N\times D_v}$ is the feature matrix of the $v$-th view. The corresponding latent representation is denoted by $\mathbf{Z}^{v}\in\mathbb{R}^{N\times d_v}$, where $d_v$ is the latent dimension.

Different views typically characterize the same samples from heterogeneous perspectives and may contain complementary information unavailable in the other views. Directly mapping all views into a common representation space may suppress such view-specific cues. Therefore, LSVR employs an independent autoencoder for each view to extract latent representations to retain its intrinsic information. Formally, for the $v$-th view, the encoder $\mathcal{E}^{v}$ maps the input features into the latent space, and the decoder $\mathcal{D}^{v}$ reconstructs the original observations:
\begin{equation}
    \mathbf{Z}^{v}
    =
    \mathcal{E}^{v}\left(\mathbf{X}^{v}\right),
    \quad
    \hat{\mathbf{X}}^{v}
    =
    \mathcal{D}^{v}\left(\mathbf{Z}^{v}\right),
\end{equation}
where $\hat{\mathbf{X}}^{v}$ denotes the reconstructed feature of the $v$-th view. After that, LSVR minimizes the average reconstruction loss across all views:
\begin{equation}
    \mathcal{L}_{\mathrm{rec}}
    =
    \frac{1}{V}
    \sum_{v=1}^{V}
    ||
    \mathbf{X}^{v}
    -
    \hat{\mathbf{X}}^{v}
    ||_{\mathrm{F}}^{2},
    \label{eq:reconstruction}
\end{equation}
where $\|\cdot\|_{\mathrm{F}}^{2}$ denotes the squared Frobenius norm. 

Minimizing $\mathcal{L}_{\mathrm{rec}}$ encourages preserving the information carried by each view without enforcing premature cross-view alignment, thereby providing view-specific representations for the subsequent sample-level reliability assessment.

\subsection{Sample-Specific View Reliability Assessment and Graph Fusion}

Given the learned representations, the key is to determine how reliably each view characterizes each individual sample. As discussed before, a globally shared view weight cannot capture such sample-wise variations. Since clustering structures can be reflected by local relations among samples, LSVR evaluates the reliability of a sample-view pair through the neighbor relations induced by that view. Specifically, LSVR constructs a KNN graph, which can provide the local structural evidence, from each view-specific representation. For sample $i$, its neighborhood in view $v$ is defined as
\begin{equation}
    \mathcal{N}_{i}^{v}
    =
    \mathrm{KNN}_{k_r}
    \left(
    \mathbf{z}_{i}^{v};
    \mathbf{Z}^{v}
    \right),
\end{equation}
where $\mathbf{z}_{i}^{v}$ denotes the latent representation in view $v$, and $\mathcal{N}_{i}^{v}$ contains the indices of its $k_r$ nearest neighbors in the corresponding latent space.

These neighborhoods characterize how each view organizes samples locally and thus provide structural evidence for clustering. As discussed in the Introduction, neighborhood relations corroborated across views are more likely to reflect the shared cluster structure. However, cross-view disagreement should not be directly interpreted as unreliability, since it may arise from either noisy local relations or complementary information unique to the current view. To distinguish these two cases, LSVR evaluates each sample-view neighborhood from two complementary perspectives, $i.e.$, inter-view verifiability and intra-view specificity.

Mathematically, for a target view $u$, we define a directional reconstruction error by using the neighbors of sample $i$ identified in view $v$ to reconstruct itself in view $u$:
\begin{equation}
	e_{i}^{(u\leftarrow v)}
	=
	||
	\mathbf{z}_{i}^{u}
	-
	\frac{1}{k_r}
	\sum_{j\in\mathcal{N}_{i}^{v}}
	\mathbf{z}_{j}^{u}
	||_{2}^{2}.
	\label{eq:directional_error}
\end{equation}
A smaller $e_{i}^{(u\leftarrow v)}$ indicates that the neighborhood of sample $i$ identified in view $v$ receives stronger support from view $u$.

LSVR first assesses the inter-view verifiability of each sample-view neighborhood. If the neighborhood $\mathcal{N}_{i}^{v}$ captures reliable local semantics for sample $i$, the same neighbors should also reconstruct this sample well in the remaining views. Accordingly, we aggregate the outward reconstruction errors from view $v$ as
\begin{equation}
    \mathrm{Out}_{i}^{v}
    =
    \frac{1}{V-1}
    \sum_{u=1, u\neq v}^{V}
    e_{i}^{(u\leftarrow v)}.
    \label{eq:out_error}
\end{equation}
A smaller $\mathrm{Out}_{i}^{v}$ indicates stronger cross-view support for the neighborhood identified in view $v$. To alleviate scale discrepancies across views, we normalize $\mathrm{Out}_{i}^{v}$ by the mean outward error of view $v$ over all samples, yielding $\widetilde{\mathrm{Out}}_{i}^{v}$. The inter-view verifiability score is then defined as
\begin{equation}
    R_{i}^{v}
    =
    \exp (
    -\frac{\widetilde{\mathrm{Out}}_{i}^{v}}{\tau_r}
    ),
    \label{eq:inter_view_verifiability}
\end{equation}
where $\tau_r$ is a temperature parameter.
A larger $R_{i}^{v}$ indicates that the neighborhood of sample $i$ identified in view $v$ is more strongly supported by the remaining views.

LSVR next evaluates intra-view specificity by reversing the reconstruction direction. For view $v$, LSVR utilizes the neighborhoods of sample $i$ from the remaining views to reconstruct itself in current view $v$. The resulting inward errors are aggregated as
\begin{equation}
    \mathrm{In}_{i}^{v}
    =
    \frac{1}{V-1}
    \sum_{u=1, u\neq v}^{V}
    e_{i}^{(v\leftarrow u)}.
    \label{eq:in_error}
\end{equation}
Similarly, LSVR normalizes $\mathrm{In}_{i}^{v}$ by the mean inward error of view $v$ over all samples to yield $\widetilde{\mathrm{In}}_{i}^{v}$, and defines the intra-view specificity score as
\begin{equation}
    C_{i}^{v}
    =
    \log(
    1+\widetilde{\mathrm{In}}_{i}^{v}
    ).
    \label{eq:intra_view_specificity}
\end{equation}
A larger $C_{i}^{v}$ indicates that sample $i$ in view $v$ is less accurately reconstructed by neighborhoods derived from the remaining views, suggesting that the current view preserves information not fully captured by the others. Nevertheless, high specificity alone cannot establish reliability, as it may originate from either valuable view-specific information or corrupted local structure. Consequently, LSVR treats intra-view specificity as a complementary cue.

Subsequently, LSVR combines inter-view verifiability and intra-view specificity to quantify the contribution of each view to every sample:
\begin{equation}
	S_{i}^{v}
	=
	\left(R_{i}^{v}\right)^{\alpha}
	\left(1+\beta C_{i}^{v}\right),
	\label{eq:view_score}
\end{equation}
where $\alpha$ controls the influence of inter-view verifiability, while $\beta$ adjusts the contribution of intra-view specificity.
Here, the first factor provides the primary reliability assessment through cross-view support, while the second factor serves as an auxiliary adjustment based on the distinctive information preserved in the current view.

The view scores are then normed across views for each sample:
\begin{equation}
	w_{i}^{v}
	=
	\frac{S_{i}^{v}}
	{\sum_{q=1}^{V} S_{i}^{q}},
	\label{eq:sample_view_weight}
\end{equation}
which satisfies $\sum_{v=1}^{V}w_{i}^{v}=1$. Since the normalization is performed independently for each sample, the same view can make different contributions to different samples.

Let $\mathbf{A}^{v}$ denote the Gaussian-weighted KNN affinity graph constructed from $\mathbf{Z}^{v}$. LSVR uses $w_i^v$ to weight the local relations associated with sample $i$ in this view and constructs the fused graph $\mathbf{B}$ as
\begin{equation}
	B_{ij}
	=
	\sum_{v=1}^{V}
	w_{i}^{v}A_{ij}^{v}.
	\label{eq:directed_graph_fusion}
\end{equation}
Thus, $B_{ij}$ integrates the view-specific affinities according to the reliability of each view for sample $i$. The fused graph therefore captures sample-wise variations in view reliability.

Since the sample-specific weights are associated with the source samples, $\mathbf{B}$ is generally asymmetric. LSVR therefore symmetrizes $\mathbf{B}$ to obtain the revised graph $\mathbf{A}$:
\begin{equation}
    A_{ij}
    =
    B_{ij}+B_{ji},
    \label{eq:fused_graph}
\end{equation}
where we set $A_{ii}=0$ to prevent trivial self-affinities from affecting the subsequent selection of structural relations. 

The resulting fused graph $\mathbf{A}$ integrates sample-adaptive neighborhood evidence across views and can provide structural supervision for refining view-specific representations.

\subsection{Fused Graph-Guided Representation Refinement}

View-wise reconstruction preserves the information of individual views but does not explicitly enforce the reliable neighborhood relations revealed by multi-view fusion. To incorporate such structural knowledge into representation learning, LSVR utilizes the above fused graph $\mathbf{A}$ to supervise the view-specific encoders. In this way, the representations of different views can be refined according to the sample-adaptive neighborhood relations.

To derive reliable structural supervision from $\mathbf{A}$, LSVR selects high-confidence neighborhood relations rather than using all fused affinities. Specifically, for each sample $i$, LSVR retains the $k_p$ samples with the largest off-diagonal affinities in the $i$-th row of $\mathbf{A}$, whose indices form the set $\mathcal{P}_{i}$. Based on it, LSVR constructs the structural supervision graph $\mathbf{P}$ as

\begin{equation}
	P_{ij}
	=
	\left\{
	\begin{array}{ll}
		1, & j\in\mathcal{P}_{i},\\[2pt]
		0, & j\notin\mathcal{P}_{i}.
	\end{array}
	\right.
	\label{eq:pseudo_neighbor_graph}
\end{equation}

Subsequently, LSVR uses the selected relations in $\mathbf{P}$ to supervise view-specific representation learning. For each high-confidence relation with $P_{ij}=1$, LSVR minimizes the latent distance between samples $i$ and $j$ in every view, weighted by the sample-specific view reliability:
\begin{equation}
	\mathcal{L}_{\mathrm{graph}}
	=
	\frac{1}{N k_p}
	\sum_{v=1}^{V}
	\sum_{i=1}^{N}
	w_i^v
	\sum_{j=1}^{N}
	P_{ij}
	\left\|
	\mathbf{z}_i^v-\mathbf{z}_j^v
	\right\|_2^2.
	\label{eq:graph_loss}
\end{equation}
Minimizing $\mathcal{L}_{\mathrm{graph}}$ encourages each sample to approach its selected neighbors, with stronger constraints imposed in views that are more reliable for that sample. In this way, the sample-adaptive structure encoded by the fused graph is fed back to refine the latent representations.

Overall, LSVR jointly optimizes the reconstruction and graph objectives:
\begin{equation}
	\mathcal{L}
	=
	\mathcal{L}_{\mathrm{rec}}
	+
	\lambda\mathcal{L}_{\mathrm{graph}},
	\label{eq:overall_loss}
\end{equation}
where $\lambda$ controls the trade-off between the two objectives. 

The training process consists of two phases. LSVR first pretrains the view-specific autoencoders using the reconstruction loss to preserve the intrinsic information of individual views. Then, LSVR introduces the graph loss for joint optimization to incorporate sample-adaptive structural relations inferred from multiple views. During the second phase, LSVR periodically updates the view-specific graphs, sample-specific weights, fused graph, and structural supervision graph based on the refined representations. The updated structures subsequently guide representation learning, forming an iterative refinement process.
Finally, LSVR applies spectral clustering to the resulting fused graph to obtain the cluster assignments.

\section{Experiments}
\subsection{Experimental Setting}

We conduct experiments on seven public datasets to evaluate the proposed LSVR, with their statistics summarized in Supplementary Material. Among them, BDGP~\cite{BDGP}, Amazon~\cite{Amazon}, COIL~\cite{COIL}, and DIGIT~\cite{DIGIT} contain relatively balanced information across views and exhibit clear cluster structures. We further construct corrupted variants of these four datasets to evaluate different methods under varying levels of sample-specific view imbalance. 
Specifically, for each sample, we randomly select half of its views and corrupt each selected sample-view pair by mixing it with a sample from a different class in the same view:
\begin{equation}
	\widetilde{\mathbf{x}}_{i}^{v}
	=
	(1-\rho)\mathbf{x}_{i}^{v}
	+
	\rho\mathbf{x}_{j}^{v},
	\qquad y_i \neq y_j,
	\label{eq:synthetic_corruption}
\end{equation}
where $\rho\in\{0.1,0.3,0.5\}$ controls the corruption intensity, with a larger $\rho$ introducing more information from samples of different classes. Notably, the class labels are used only to construct the corrupted variants and are not involved in model training.

In addition, we include three challenging real-world datasets, $i.e.$, DHA~\cite{DHA}, RGB-D~\cite{RGB-D}, and NUS-WIDE~\cite{NUS-WIDE}. These datasets contain heterogeneous views across samples, providing complementary evaluations beyond controlled synthetic corruption.

Three widely used clustering metrics, $i.e.$, Normalized Mutual Information (NMI), Accuracy (ACC), and Adjusted Rand Index (ARI) are adopted for performance evaluation.

\begin{table*}[!t]
	\centering
	\small
	\setlength{\tabcolsep}{4pt}
	\renewcommand{\arraystretch}{1}
	\begin{tabular}{cl*{13}{c}}
		\toprule
		\multirow{2}{*}{Intensity}
		& \multirow{2}{*}{Method}
		& \multicolumn{3}{c}{BDGP}
		& \multicolumn{3}{c}{DIGIT}
		& \multicolumn{3}{c}{COIL}
		& \multicolumn{3}{c}{Amazon}
		& \multirow{2}{*}{Avg.} \\
		\cmidrule(lr){3-5}
		\cmidrule(lr){6-8}
		\cmidrule(lr){9-11}
		\cmidrule(lr){12-14}
		& & ACC & NMI & ARI
		& ACC & NMI & ARI
		& ACC & NMI & ARI
		& ACC & NMI & ARI
		& \\
		\midrule
		
		\multirow{10}{*}{10\%}
		& DEC-BestV
		& 51.41 & 33.41 & 26.03
		& 40.62 & 36.54 & 24.53
		& 48.97 & 55.89 & 35.62
		& 32.79 & 21.90 & 13.98
		& 35.14 \\
		
		& DEC-WorstV
		& 42.90 & 19.29 & 15.86
		& 34.49 & 32.75 & 20.13
		& 44.14 & 52.68 & 32.23
		& 29.27 & 19.52 & 12.22
		& 29.62 \\
		
		& DIMVC
		& \textbf{94.86} & \underline{87.26} & \underline{87.61}
		& \underline{87.00} & 90.46 & \underline{83.95}
		& 81.39 & 88.56 & 78.15
		& 42.59 & 40.97 & 26.54
		& 74.11 \\
		
		& GPMVC
		& 27.24 & 5.89 & 7.58
		& 13.17 & 1.18 & 0.22
		& 23.19 & 19.60 & 14.26
		& 12.01 & 0.39 & 0.31
		& 10.42 \\
		
		& DSMVC
		& 62.22 & 47.77 & 36.51
		& 83.24 & 83.26 & 75.99
		& \underline{96.14} & 95.51 & \underline{92.48}
		& 38.89 & 28.33 & 18.61
		& 63.25 \\
		
		& CPSPAN
		& 88.19 & 79.56 & 78.86
		& 78.84 & 76.98 & 68.22
		& 70.36 & 82.96 & 66.98
		& 52.06 & 46.96 & 34.90
		& 68.74 \\
		
		& SDMVC
		& 78.40 & 67.33 & 64.43
		& 85.70 & 88.57 & 82.38
		& 80.53 & 88.57 & 76.38
		& 39.90 & 35.18 & 23.44
		& 67.57 \\
		
		& CoMVC
		& 50.86 & 36.63 & 25.44
		& 59.14 & 54.88 & 42.44
		& 82.03 & 87.66 & 77.44
		& 34.15 & 23.83 & 15.07
		& 49.13 \\
		
		& MVCAN
		& 94.08 & 86.76 & \textbf{87.94}
		& 84.68 & \underline{91.61} & 83.00
		& 92.00 & \underline{97.07} & 92.26
		& \underline{75.53} & \underline{80.57} & \underline{69.00}
		& \underline{86.21} \\
		
		& \textbf{LSVR (Ours)}
		& \underline{94.38} & \textbf{87.27} & 87.31
		& \textbf{99.48} & \textbf{98.52} & \textbf{98.86}
		& \textbf{100.00} & \textbf{100.00} & \textbf{100.00}
		& \textbf{92.80} & \textbf{87.03} & \textbf{84.71}
		& \textbf{94.20} \\
		
		\midrule
		
		\multirow{10}{*}{30\%}
		& DEC-BestV
		& 46.16 & 23.43 & 18.26
		& 32.48 & 24.87 & 15.78
		& 47.56 & 52.89 & 34.00
		& 31.55 & 19.79 & 12.58
		& 29.95 \\
		
		& DEC-WorstV
		& 36.64 & 13.94 & 10.29
		& 27.66 & 18.71 & 10.78
		& 43.11 & 49.31 & 30.04
		& 26.84 & 15.76 & 9.59
		& 24.39 \\
		
		& DIMVC
		& \underline{87.84} & \underline{72.12} & \underline{71.51}
		& 86.44 & 87.05 & 81.46
		& 79.58 & 85.72 & 74.44
		& 40.06 & 34.81 & 23.22
		& 68.69 \\
		
		& GPMVC
		& 23.11 & 0.79 & 0.71
		& 12.26 & 0.64 & 0.23
		& 21.30 & 15.49 & 9.04
		& 12.11 & 0.78 & -0.01
		& 8.04 \\
		
		& DSMVC
		& 63.52 & 41.41 & 33.92
		& 90.64 & 88.41 & 84.86
		& \underline{94.55} & 93.67 & 89.55
		& 35.63 & 23.93 & 15.17
		& 62.94 \\
		
		& CPSPAN
		& 83.25 & 69.04 & 66.92
		& 74.87 & 71.64 & 62.63
		& 76.72 & 80.74 & 69.43
		& 46.49 & 39.61 & 28.24
		& 64.13 \\
		
		& SDMVC
		& 74.85 & 59.80 & 57.39
		& 73.62 & 77.98 & 67.65
		& 83.50 & 88.22 & 78.51
		& 35.68 & 25.96 & 17.77
		& 61.74 \\
		
		& CoMVC
		& 47.26 & 31.24 & 21.46
		& 56.86 & 52.60 & 40.78
		& 80.42 & 86.71 & 77.55
		& 26.94 & 16.09 & 9.45
		& 45.61 \\
		
		& MVCAN
		& 73.86 & 56.64 & 55.09
		& \underline{92.38} & \underline{94.63} & \underline{91.03}
		& 90.89 & \underline{95.64} & \underline{89.92}
		& \underline{64.92} & \underline{69.34} & \underline{56.57}
		& \underline{77.58} \\
		
		& \textbf{LSVR (Ours)}
		& \textbf{87.94} & \textbf{73.40} & \textbf{73.14}
		& \textbf{98.28} & \textbf{95.52} & \textbf{96.20}
		& \textbf{99.25} & \textbf{98.58} & \textbf{98.35}
		& \textbf{80.77} & \textbf{75.95} & \textbf{67.24}
		& \textbf{87.05} \\
		
		\midrule
		
		\multirow{10}{*}{50\%}
		& DEC-BestV
		& 36.61 & 11.70 & 9.60
		& 24.56 & 13.18 & 8.18
		& 37.83 & 31.33 & 19.10
		& 25.12 & 11.41 & 7.17
		& 19.65 \\
		
		& DEC-WorstV
		& 30.87 & 5.76 & 4.60
		& 23.28 & 11.08 & 6.72
		& 33.22 & 28.84 & 17.01
		& 21.34 & 8.60 & 5.03
		& 16.36 \\
		
		& DIMVC
		& \underline{64.62} & 33.76 & 30.62
		& \underline{67.82} & \underline{60.52} & \underline{52.57}
		& 67.00 & 75.55 & 60.07
		& 27.36 & 17.48 & 8.84
		& 47.18 \\
		
		& GPMVC
		& 23.13 & 0.78 & 0.30
		& 12.09 & 0.62 & 0.06
		& 19.33 & 10.09 & 5.29
		& 12.09 & 0.63 & 0.01
		& 7.03 \\
		
		& DSMVC
		& 55.40 & 23.79 & 22.23
		& 57.72 & 49.39 & 39.33
		& \underline{88.11} & \underline{89.84} & \underline{83.92}
		& 26.19 & 14.37 & 8.07
		& 46.53 \\
		
		& CPSPAN
		& 58.30 & 34.39 & 26.16
		& 57.94 & 52.15 & 41.46
		& 67.17 & 72.48 & 58.02
		& \underline{39.56} & \underline{29.26} & \underline{20.09}
		& 46.42 \\
		
		& SDMVC
		& 58.06 & 35.71 & 33.28
		& \textbf{68.88} & 58.37 & 51.17
		& 70.83 & 75.99 & 62.59
		& 25.77 & 17.44 & 8.58
		& \underline{47.22} \\
		
		& CoMVC
		& 45.27 & 16.84 & 14.40
		& 40.22 & 27.83 & 18.50
		& 68.67 & 74.78 & 61.58
		& 20.85 & 10.05 & 4.92
		& 33.66 \\
		
		& MVCAN
		& 63.74 & \underline{36.51} & \underline{35.45}
		& 39.32 & 50.86 & 30.80
		& 80.47 & 82.35 & 73.48
		& 30.10 & 26.52 & 16.24
		& 47.15 \\
		
		& \textbf{LSVR (Ours)}
		& \textbf{71.18} & \textbf{40.56} & \textbf{41.27}
		& 63.48 & \textbf{68.36} & \textbf{58.15}
		& \textbf{94.47} & \textbf{91.18} & \textbf{88.36}
		& \textbf{49.95} & \textbf{48.49} & \textbf{23.93}
		& \textbf{61.62} \\
		
		\bottomrule
	\end{tabular}
	\caption{Clustering performance comparison (\%) of MVC methods and single-view DEC baselines on four synthetically imbalanced multi-view datasets. Avg. denotes the average over the twelve	dataset-metric combinations under each corruption intensity. The best result is highlighted in bold, while the second-best result is underlined.}
	\label{tab:synthetic_results}
\end{table*}

\begin{table*}[!t]
	\centering
	\small
	\setlength{\tabcolsep}{6pt}
	\renewcommand{\arraystretch}{1}
	\begin{tabular}{l*{10}{c}}
		\toprule
		\multirow{2}{*}{Method}
		& \multicolumn{3}{c}{DHA}
		& \multicolumn{3}{c}{RGB-D}
		& \multicolumn{3}{c}{NUS-WIDE}
		& \multirow{2}{*}{Avg.} \\
		\cmidrule(lr){2-4}
		\cmidrule(lr){5-7}
		\cmidrule(lr){8-10}
		& ACC & NMI & ARI
		& ACC & NMI & ARI
		& ACC & NMI & ARI
		& \\
		\midrule
		
		DEC-BestV
		& 24.22 & 44.32 & 16.07
		& 30.52 & 17.48 & 9.66
		& 39.23 & 30.91 & 21.76
		& 26.02 \\
		
		DEC-WorstV
		& 19.96 & 35.02 & 10.95
		& 21.68 & 3.80 & 1.26
		& 31.69 & 20.90 & 13.81
		& 17.67 \\
		
		DIMVC
		& 56.94 & 71.12 & 42.66
		& 42.89 & 36.76 & \textbf{27.77}
		& \underline{54.88} & \underline{44.81} & \underline{35.62}
		& 45.94 \\
		
		GPMVC
		& 12.80 & 17.47 & 0.20
		& 12.67 & 2.36 & 0.03
		& 14.64 & 2.73 & 0.48
		& 7.04 \\
		
		DSMVC
		& 73.99 & 79.40 & 59.34
		& 45.51 & \textbf{39.66} & \underline{27.61}
		& 53.69 & 38.68 & 31.52
		& \underline{49.93} \\
		
		CPSPAN
		& 64.97 & 75.78 & 50.44
		& 38.81 & 34.75 & 20.51
		& 42.92 & 34.80 & 24.04
		& 43.00 \\
		
		SDMVC
		& 68.03 & 78.86 & 55.98
		& 40.86 & 34.16 & 23.13
		& 39.91 & 29.90 & 21.20
		& 43.56 \\
		
		CoMVC
		& 64.47 & 76.83 & 53.14
		& 35.46 & 33.61 & 19.60
		& 51.03 & 37.12 & 29.84
		& 44.57 \\
		
		MVCAN
		& \underline{81.86} & \underline{85.90} & \underline{70.82}
		& 41.14 & \underline{37.29} & 23.04
		& 42.16 & 34.73 & 25.17
		& 49.12 \\
		
		\textbf{LSVR (Ours)}
		& \textbf{86.54} & \textbf{88.72} & \textbf{78.03}
		& \textbf{45.89} & 36.20 & 23.98
		& \textbf{63.44} & \textbf{52.08} & \textbf{41.66}
		& \textbf{57.39} \\
		
		\bottomrule
	\end{tabular}
	\caption{Clustering performance comparison (\%) on three
		real-world multi-view datasets. Avg. denotes the average over
		the nine dataset-metric combinations. The best result for each
		metric is highlighted in bold, while the second-best result is
		underlined.}
	\label{tab:real_world_results}
\end{table*}

\subsection{Implementation Details}

LSVR is optimized using the Adam optimizer with a learning rate of $10^{-4}$. The training process consists of $500$ epochs. LSVR first pretrains the view-specific autoencoders for $200$ epochs using only the reconstruction objective. After that, it jointly optimizes the reconstruction and graph objectives for the remaining $300$ epochs. During this phase, the autoencoders are updated every epoch, while the view-specific graphs, sample-specific weights, and fused graph are refreshed every $10$ epochs.

Unless otherwise specified, the graph neighborhood size $k_g$ and pseudo-neighborhood size $k_p$ are set to $20$ and $10$, respectively. For BDGP and NUS-WIDE, we set $k_g=200$ and $k_p=5$, to accommodate the relatively dispersed local structure of BDGP and the diverse neighborhood structure of NUS-WIDE, respectively. The reliability exponent $\alpha$ and specificity coefficient $\beta$ are fixed as $2$ and $0.1$, respectively. All experiments can be conducted in a single NVIDIA RTX 3090 GPU.

\subsection{Experimental Results}

We evaluate LSVR on four synthetically imbalanced and three real-world datasets against eight methods: DEC~\cite{DEC}, DIMVC~\cite{DIMVC}, GPMVC~\cite{GP-MVC}, DSMVC~\cite{DSMVC}, CPSPAN~\cite{CPSPAN}, SDMVC~\cite{SDMVC}, CoMVC~\cite{CoMVC}, and MVCAN~\cite{MVCAN}. For DEC, the best- and worst-performing views are reported as DEC-BestV and DEC-WorstV, respectively.

As shown in Table~\ref{tab:synthetic_results}, LSVR ranks first in $33$ of the $36$ settings. Its advantage is particularly clear on Amazon, where it improves ACC and ARI over the strongest competitor by $17.27\%$ and $15.71\%$, respectively, at the $10\%$ intensity. Despite stronger corruption, LSVR remains best in $11$ of the $12$ settings at the $50\%$ intensity. It ranks first on all metrics for BDGP, COIL, and Amazon, and achieves the highest NMI and ARI on DIGIT. On Amazon at this intensity, LSVR exceeds the second-best method by $10.39\%$ in ACC and $19.23\%$ in NMI. Averaged across the four datasets and three metrics, its gains over the runner-up are $7.99\%$, $9.47\%$, and $14.40\%$ at intensities of $10\%$, $30\%$, and $50\%$, respectively. The increasing margins show that sample-specific reliability assessment remains effective under more severe view imbalance. LSVR also consistently outperforms the DEC baselines, confirming the benefit of reliability-guided multi-view integration.

\begin{table*}[!t]
	\centering
	\small
	\setlength{\tabcolsep}{8.5pt}
	\begin{tabular}{ccc*{9}{c}}
		\toprule
		\multicolumn{3}{c}{Components}
		& \multicolumn{3}{c}{BDGP ($\rho=0.5$)}
		& \multicolumn{3}{c}{DIGIT ($\rho=0.5$)}
		& \multicolumn{3}{c}{DHA (Real)} \\
		\cmidrule(lr){1-3}
		\cmidrule(lr){4-6}
		\cmidrule(lr){7-9}
		\cmidrule(lr){10-12}
		$R$ & $C$ & $B$
		& ACC & NMI & ARI
		& ACC & NMI & ARI
		& ACC & NMI & ARI \\
		\midrule
		
		& $\checkmark$ & $\checkmark$
		& 43.28 & 21.17 & 15.15
		& 58.00 & 54.87 & 47.52
		& 75.69 & 82.86 & 66.31 \\
		
		$\checkmark$ & & $\checkmark$
		& 44.56 & 27.40 & 17.53
		& 63.29 & 68.01 & 57.86
		& 81.24 & 86.81 & 72.32 \\
		
		$\checkmark$ & $\checkmark$ &
		& 38.47 & 20.78 & 11.02
		& 55.42 & 65.33 & 48.06
		& 62.65 & 70.96 & 47.37 \\
		
		$\checkmark$ & $\checkmark$ & $\checkmark$
		& \textbf{71.18} & \textbf{40.56} & \textbf{41.27}
		& \textbf{63.48} & \textbf{68.36} & \textbf{58.15}
		& \textbf{86.54} & \textbf{88.72} & \textbf{78.03} \\
		\bottomrule
	\end{tabular}
	\caption{Ablation results of the proposed components.
		$R$, $C$, and $B$ denote inter-view verifiability,
		intra-view specificity, and fused graph-guided representation
		refinement, respectively. The best results are highlighted
		in bold.}
	\label{tab:ablation}
\end{table*}

Table~\ref{tab:real_world_results} reports results on three real-world datasets with naturally varying view informativeness. LSVR achieves the best ACC, NMI, and ARI on DHA and NUS-WIDE, ranking first in $7$ of the $9$ settings. On DHA, it surpasses the strongest competitor by $4.68\%$, $2.82\%$, and $7.21\%$ in ACC, NMI, and ARI, respectively; the corresponding gains on NUS-WIDE are $8.56\%$, $7.27\%$, and $6.04\%$. Averaged across the three datasets and metrics, LSVR exceeds the second-best score by $7.46\%$, confirming its effectiveness under natural view imbalance.

\begin{figure}[htbp]
    \centering
    \includegraphics[width=0.9\columnwidth]{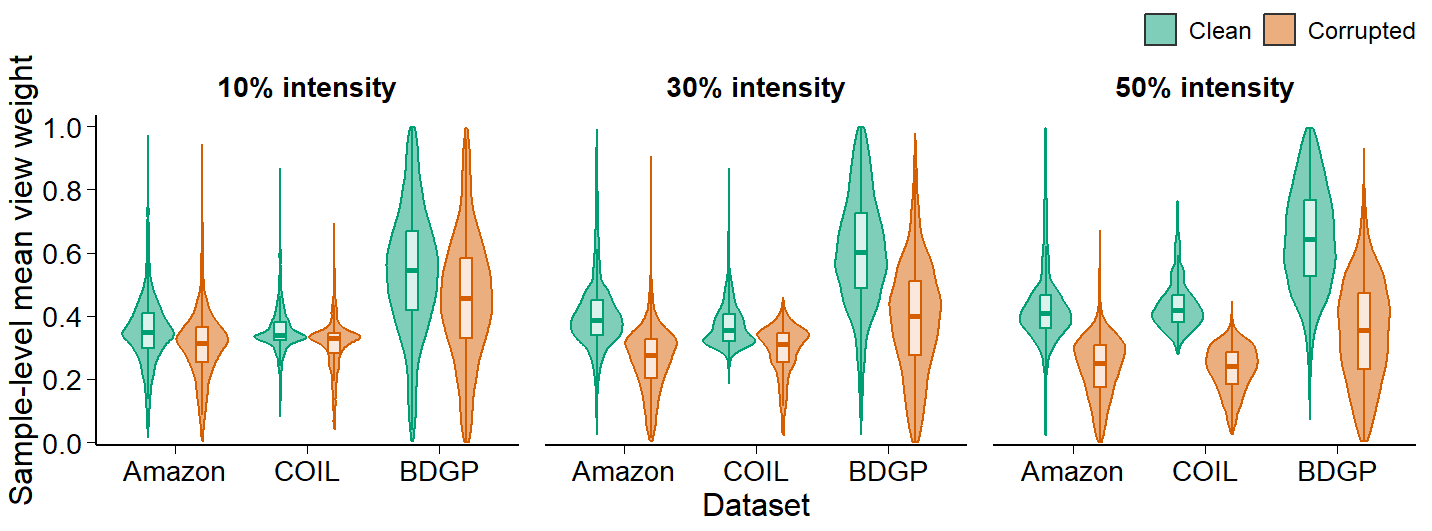}
    \caption{Distributions of the learned sample-specific view weights assigned to clean and corrupted sample-view observations on Amazon, COIL, and BDGP under imbalance intensities of 10\%, 30\%, and 50\%. As the corruption intensity increases, the weight separation between clean and corrupted observations becomes more pronounced, indicating that LSVR can adaptively distinguish their reliability.}
    \label{fig:weight_distribution}
\end{figure}

To assess the learned sample-specific weights, Fig.~\ref{fig:weight_distribution} compares clean and corrupted sample-view observations. Clean observations generally receive higher weights, and the gap becomes clearer as corruption increases, especially at $50\%$. This indicates that LSVR adapts its weights to sample-level reliability and suppresses unreliable information during graph fusion.

\subsection{Ablation Study}

We evaluate the contributions of inter-view verifiability $R$, intra-view specificity $C$, and the fused graph-guided representation refinement $B$. Experiments are conducted on BDGP and DIGIT with $\rho=0.5$, together with the real-world DHA dataset. The variants containing only $R$ or $C$ retain the corresponding criterion in sample-specific reliability assessment. The variant without $B$ retains both $R$ and $C$ for graph fusion but omits representation refinement.

As shown in Table~\ref{tab:ablation}, LSVR achieves the best results across all $9$ evaluation settings. Removing either $R$ or $C$ causes consistent performance degradation, confirming that both criteria contribute complementary information to reliability estimation. The degradation caused by removing $R$ is consistently larger than that caused by removing $C$. This is consistent with LSVR's design, where inter-view verifiability provides the primary reliability basis and intra-view specificity serves as an auxiliary cue. The improvement over the variant without boosting further verifies the effectiveness of fused-graph-guided refinement.

\begin{figure}[htbp]
    \centering
    \includegraphics[width=0.9\columnwidth]{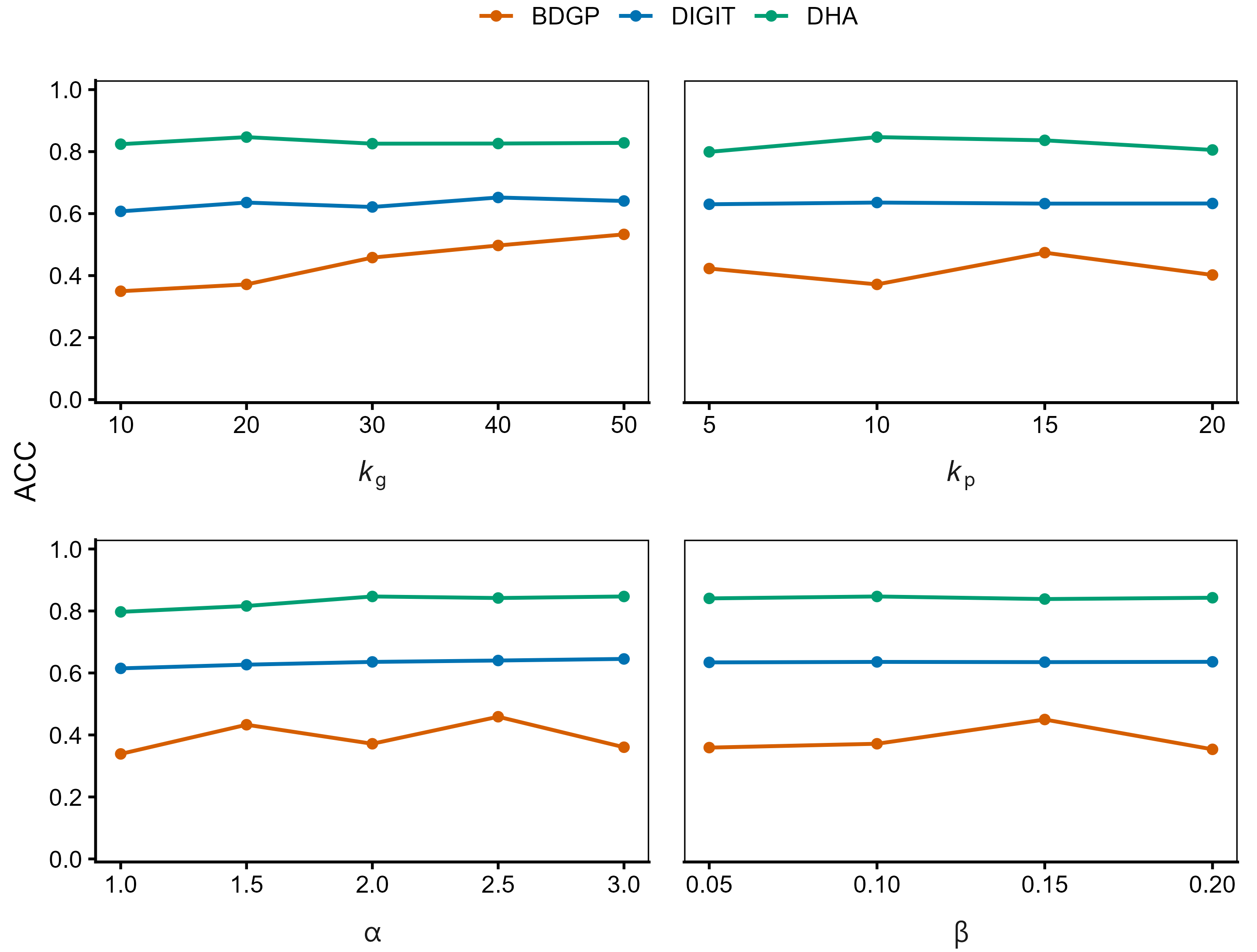}
    \caption{Sensitivity of the graph neighborhood size $k_g$, pseudo-neighborhood size $k_p$, reliability exponent $\alpha$, and specificity coefficient $\beta$ on BDGP, DIGIT, and DHA. When varying $k_p$, $\alpha$, or $\beta$, $k_g$ is fixed at 20.}
    \label{fig:parameter_sensitivity}
\end{figure}

\subsection{Parameter Sensitivity}
We examine the sensitivity of LSVR to the graph neighborhood size $k_g$, pseudo-neighborhood size $k_p$, reliability exponent $\alpha$, and specificity coefficient $\beta$. Experiments are conducted on BDGP and DIGIT with $\rho=0.5$, together with the real-world DHA dataset. 
As shown in Fig.~\ref{fig:parameter_sensitivity}, LSVR maintains stable performance across the evaluated values of $k_p$, $\alpha$, and $\beta$ on all three datasets. Varying $k_g$ has little influence on DIGIT and DHA, whereas BDGP exhibits relatively noticeable fluctuations when $k_g$ ranges from 10 to 50, suggesting that graph construction on BDGP is more sensitive to the amount of local neighborhood information captured. These results indicate that LSVR is generally insensitive to parameter changes, although the selection of $k_g$ may depend more strongly on the local structure of the dataset.

\section{Conclusion}

In this work, we investigated the practical yet under-explored view imbalance problem in multi-view clustering. To address this problem, we proposed LSVR to estimate view reliability at the sample granularity, built on the principle that a reliable sample-view neighborhood should be supported by the remaining views while preserving distinctive information in the current view. Accordingly, LSVR introduces inter-view verifiability and intra-view specificity to derive sample-specific view weights, construct a reliability-aware fused graph, and exploit its high-confidence relations to refine view-specific representations. Extensive experiments on seven benchmark datasets demonstrated that LSVR achieves superior overall clustering performance and exhibits milder performance degradation as the degree of view imbalance increases. Future work will extend sample-specific reliability modeling to incomplete or partially aligned multi-view data and improve its scalability to larger datasets.

\section{Acknowledgments}
This work was supported in part by China National Postdoctoral Program for Innovative Talents under Grant BX20250392; in part by the National Natural Science Foundation of China under Grant 62606005; in part by Fundamental and Interdisciplinary Disciplines Breakthrough Plan of the Ministry of Education of China under Grant JYB2025XDXM610; in part by the Fundamental Research Funds for the Central Universities under Grant CJ202303, 20826041K4049; in part by Sichuan Science and Technology Planning Project under Grant 2024NSFTD0038; and in part by Tianfu Jincheng Laboratory Funds under Grant TFJCPI20250041.

\raggedbottom
\bibliography{refs}

@inproceedings{mvcln,
   title={Partially View-aligned Representation Learning with Noise-robust Contrastive Loss},
   author={Yang, Mouxing and Li, Yunfan and Huang, Zhenyu and Liu, Zitao and Hu, Peng and Peng, Xi},
   booktitle={Proceedings of the IEEE/CVF Conference on Computer Vision and Pattern Recognition (CVPR)},
   month={June},
   year={2021}
}

@inproceedings{imbalance2,
  title={Enhanced then progressive fusion with view graph for multi-view clustering},
  author={Dong, Zhibin and Liu, Meng and Wang, Siwei and Liang, Ke and Zhang, Yi and Liu, Suyuan and Jin, Jiaqi and Liu, Xinwang and Zhu, En},
  booktitle={Proceedings of the Computer Vision and Pattern Recognition Conference},
  pages={15518--15527},
  year={2025}
}

@inproceedings{imbalance3,
  title={Test-time adaptation against multi-modal reliability bias},
  author={Yang, Mouxing and Li, Yunfan and Zhang, Changqing and Hu, Peng and Peng, Xi},
  booktitle={The twelfth international conference on learning representations},
  year={2024}
}

@article{survey,
  title={Multimodal fusion on low-quality data: A comprehensive survey},
  author={Zhang, Qingyang and Wei, Yake and Han, Zongbo and Fu, Huazhu and Peng, Xi and Hu, Qinghua and Deng, Cheng and Xu, Cai and Wen, Jie and Hu, Di and others},
  journal={Information Fusion},
  pages={104437},
  year={2026},
  publisher={Elsevier}
}

@article{survey2,
  title={Two Decades of Multi-view Clustering: Taxonomy, Application, and Challenge},
  author={Liu, Xinwang and Liang, Ke and Wang, Jun and Liu, Suyuan and Wang, Xiangke and Wang, Huaimin},
  journal={IEEE Transactions on Pattern Analysis and Machine Intelligence},
  year={2025},
  publisher={IEEE}
}

@inproceedings{incomplete1,
  title={Exploring and exploiting uncertainty for incomplete multi-view classification},
  author={Xie, Mengyao and Han, Zongbo and Zhang, Changqing and Bai, Yichen and Hu, Qinghua},
  booktitle={Proceedings of the IEEE/CVF conference on computer vision and pattern recognition},
  pages={19873--19882},
  year={2023}
}

@article{align1,
  title={Scalable cross-view sample alignment for multi-view clustering with view structure similarity},
  author={Wang, Jun and Li, Zhenglai and Tang, Chang and Liu, Suyuan and Yu, Hao and Tang, Chuan and Li, Miaomiao and Liu, Xinwang},
  journal={Advances in Neural Information Processing Systems},
  volume={38},
  pages={69832--69857},
  year={2026}
}

@inproceedings{RN452,
   author = {Caesar, Holger and Bankiti, Varun and Lang, Alex H and Vora, Sourabh and Liong, Venice Erin and Xu, Qiang and Krishnan, Anush and Pan, Yu and Baldan, Giancarlo and Beijbom, Oscar},
   title = {nuscenes: A multimodal dataset for autonomous driving},
   booktitle = {Proceedings of the IEEE/CVF conference on computer vision and pattern recognition},
   pages = {11621-11631},
   year = {2020},
   type = {Conference Proceedings}
}

@inproceedings{RN460,
   author = {Cao, Xiaochun and Zhang, Changqing and Fu, Huazhu and Liu, Si and Zhang, Hua},
   title = {Diversity-induced multi-view subspace clustering},
   booktitle = {Proceedings of the IEEE conference on computer vision and pattern recognition},
   pages = {586-594},
   year = {2015},
   type = {Conference Proceedings}
}

@inproceedings{RN471,
   author = {Chen, Jie and Mao, Hua and Woo, Wai Lok and Peng, Xi},
   title = {Deep multiview clustering by contrasting cluster assignments},
   booktitle = {Proceedings of the IEEE/CVF international conference on computer vision},
   pages = {16752-16761},
   year = {2023},
   type = {Conference Proceedings}
}

@article{RN447,
   author = {Fang, Uno and Li, Man and Li, Jianxin and Gao, Longxiang and Jia, Tao and Zhang, Yanchun},
   title = {A comprehensive survey on multi-view clustering},
   journal = {IEEE Transactions on Knowledge and Data Engineering},
   volume = {35},
   number = {12},
   pages = {12350-12368},
   ISSN = {1041-4347},
   year = {2023},
   type = {Journal Article}
}

@inproceedings{RN459,
   author = {Gao, Hongchang and Nie, Feiping and Li, Xuelong and Huang, Heng},
   title = {Multi-view subspace clustering},
   booktitle = {Proceedings of the IEEE international conference on computer vision},
   pages = {4238-4246},
   year = {2015},
   type = {Conference Proceedings}
}

@article{RN448,
   author = {Ghamisi, Pedram and Rasti, Behnood and Yokoya, Naoto and Wang, Qunming and Hofle, Bernhard and Bruzzone, Lorenzo and Bovolo, Francesca and Chi, Mingmin and Anders, Katharina and Gloaguen, Richard},
   title = {Multisource and multitemporal data fusion in remote sensing: A comprehensive review of the state of the art},
   journal = {IEEE Geoscience and Remote Sensing Magazine},
   volume = {7},
   number = {1},
   pages = {6-39},
   ISSN = {2168-6831},
   year = {2019},
   type = {Journal Article}
}

@article{RN453,
   author = {Huang, Keli and Shi, Botian and Li, Xiang and Li, Xin and Huang, Siyuan and Li, Yikang},
   title = {Multi-modal sensor fusion for auto driving perception: A survey},
   journal = {arXiv preprint arXiv:2202.02703},
   year = {2022},
   type = {Journal Article}
}

@article{RN463,
   author = {Huang, Shudong and Kang, Zhao and Xu, Zenglin},
   title = {Auto-weighted multi-view clustering via deep matrix decomposition},
   journal = {Pattern Recognition},
   volume = {97},
   pages = {107015},
   ISSN = {0031-3203},
   year = {2020},
   type = {Journal Article}
}

@article{RN481,
   author = {Kumar, Abhishek and Rai, Piyush and Daume, Hal},
   title = {Co-regularized multi-view spectral clustering},
   journal = {Advances in neural information processing systems},
   volume = {24},
   year = {2011},
   type = {Journal Article}
}

@inproceedings{RN486,
   author = {Li, Xingfeng and Pan, Yuangang and Sun, Yinghui and Sun, Quansen and Tsang, Ivor W and Ren, Zhenwen},
   title = {Fast Unpaired Multi-view Clustering},
   booktitle = {IJCAI},
   pages = {4488-4496},
   year = {2024},
   type = {Conference Proceedings}
}

@inproceedings{RN473,
  author = {Li, Zhaoyang and Wang, Qianqian and Tao, Zhiqiang
            and Gao, Quanxue and Yang, Zhaohua},
  title = {Deep Adversarial Multi-view Clustering Network},
  booktitle = {Proceedings of the Twenty-Eighth International
               Joint Conference on Artificial Intelligence},
  pages = {2952--2958},
  year = {2019},
  doi = {10.24963/ijcai.2019/409}
}

@inproceedings{RN483,
   author = {Lin, Yijie and Gou, Yuanbiao and Liu, Zitao and Li, Boyun and Lv, Jiancheng and Peng, Xi},
   title = {Completer: Incomplete multi-view clustering via contrastive prediction},
   booktitle = {Proceedings of the IEEE/CVF conference on computer vision and pattern recognition},
   pages = {11174-11183},
   year = {2021},
   type = {Conference Proceedings}
}

@inproceedings{RN461,
   author = {Liu, Jialu and Wang, Chi and Gao, Jing and Han, Jiawei},
   title = {Multi-view clustering via joint nonnegative matrix factorization},
   booktitle = {Proceedings of the 2013 SIAM international conference on data mining},
   publisher = {SIAM},
   pages = {252-260},
   year = {2013},
   type = {Conference Proceedings}
}

@inproceedings{RN465,
   author = {Liu, Suyuan and Wang, Siwei and Zhang, Pei and Xu, Kai and Liu, Xinwang and Zhang, Changwang and Gao, Feng},
   title = {Efficient one-pass multi-view subspace clustering with consensus anchors},
   booktitle = {Proceedings of the AAAI conference on artificial intelligence},
   volume = {36},
   pages = {7576-7584},
   ISBN = {2374-3468},
   year = {2022},
   type = {Conference Proceedings}
}

@inproceedings{RN488,
   author = {Peng, Xiaokang and Wei, Yake and Deng, Andong and Wang, Dong and Hu, Di},
   title = {Balanced multimodal learning via on-the-fly gradient modulation},
   booktitle = {Proceedings of the IEEE/CVF conference on computer vision and pattern recognition},
   pages = {8238-8247},
   year = {2022},
   type = {Conference Proceedings}
}

@inproceedings{RN464,
   author = {Tang, Chang and Liu, Xinwang and Zhu, Xinzhong and Zhu, En and Luo, Zhigang and Wang, Lizhe and Gao, Wen},
   title = {CGD: Multi-view clustering via cross-view graph diffusion},
   booktitle = {Proceedings of the AAAI conference on artificial intelligence},
   volume = {34},
   pages = {5924-5931},
   ISBN = {2374-3468},
   year = {2020},
   type = {Conference Proceedings}
}

@inproceedings{RN470,
   author = {Trosten, Daniel J and Løkse, Sigurd and Jenssen, Robert and Kampffmeyer, Michael C},
   title = {On the effects of self-supervision and contrastive alignment in deep multi-view clustering},
   booktitle = {Proceedings of the IEEE/CVF conference on computer vision and pattern recognition},
   pages = {23976-23985},
   year = {2023},
   type = {Conference Proceedings}
}

@article{RN487,
   author = {Wang, Qianqian and Tao, Zhiqiang and Xia, Wei and Gao, Quanxue and Cao, Xiaochun and Jiao, Licheng},
   title = {Adversarial multiview clustering networks with adaptive fusion},
   journal = {IEEE transactions on neural networks and learning systems},
   volume = {34},
   number = {10},
   pages = {7635-7647},
   ISSN = {2162-237X},
   year = {2022},
   type = {Journal Article}
}

@article{RN456,
   author = {Wang, Tianshi and Li, Fengling and Zhu, Lei and Li, Jingjing and Zhang, Zheng and Shen, Heng Tao},
   title = {Cross-modal retrieval: a systematic review of methods and future directions},
   journal = {Proceedings of the IEEE},
   volume = {112},
   number = {11},
   pages = {1716-1754},
   ISSN = {0018-9219},
   year = {2025},
   type = {Journal Article}
}

@inproceedings{RN468,
   author = {Xu, Jie and Tang, Huayi and Ren, Yazhou and Peng, Liang and Zhu, Xiaofeng and He, Lifang},
   title = {Multi-level feature learning for contrastive multi-view clustering},
   booktitle = {Proceedings of the IEEE/CVF conference on computer vision and pattern recognition},
   pages = {16051-16060},
   year = {2022},
   type = {Conference Proceedings}
}

@inproceedings{RN462,
   author = {Zhao, Handong and Ding, Zhengming and Fu, Yun},
   title = {Multi-view clustering via deep matrix factorization},
   booktitle = {Proceedings of the AAAI conference on artificial intelligence},
   volume = {31},
   ISBN = {2374-3468},
   year = {2017},
   type = {Conference Proceedings}
}

@article{BDGP,
  title={Joint stage recognition and anatomical annotation of drosophila gene expression patterns},
  author={Cai, Xiao and Wang, Hua and Huang, Heng and Ding, Chris},
  journal={Bioinformatics},
  volume={28},
  number={12},
  pages={i16--i24},
  year={2012},
  publisher={Oxford University Press}
}

@inproceedings{DIGIT,
  title={COMIC: Multi-view clustering without parameter selection},
  author={Peng, Xi and Huang, Zhenyu and Lv, Jiancheng and Zhu, Hongyuan and Zhou, Joey Tianyi},
  booktitle={International conference on machine learning},
  pages={5092--5101},
  year={2019},
  organization={PMLR}
}

@techreport{COIL,
  title={Columbia object image library (coil-100)},
  author={Nene, Sameer A and Nayar, Shree K and Murase, Hiroshi and others},
  year={1996},
  institution={Technical report CUCS-006-96}
}

@inproceedings{Amazon,
  title={Adapting visual category models to new domains},
  author={Saenko, Kate and Kulis, Brian and Fritz, Mario and Darrell, Trevor},
  booktitle={European conference on computer vision},
  pages={213--226},
  year={2010},
  organization={Springer}
}

@inproceedings{DHA,
  title={Human action recognition and retrieval using sole depth information},
  author={Lin, Yan-Ching and Hu, Min-Chun and Cheng, Wen-Huang and Hsieh, Yung-Huan and Chen, Hong-Ming},
  booktitle={Proceedings of the 20th ACM international conference on Multimedia},
  pages={1053--1056},
  year={2012}
}

@inproceedings{RGB-D,
  title={End-to-end adversarial-attention network for multi-modal clustering},
  author={Zhou, Runwu and Shen, Yi-Dong},
  booktitle={Proceedings of the IEEE/CVF conference on computer vision and pattern recognition},
  pages={14619--14628},
  year={2020}
}

@inproceedings{NUS-WIDE,
  title={Nus-wide: a real-world web image database from national university of singapore},
  author={Chua, Tat-Seng and Tang, Jinhui and Hong, Richang and Li, Haojie and Luo, Zhiping and Zheng, Yantao},
  booktitle={Proceedings of the ACM international conference on image and video retrieval},
  pages={1--9},
  year={2009}
}

@inproceedings{DEC,
  title={Unsupervised deep embedding for clustering analysis},
  author={Xie, Junyuan and Girshick, Ross and Farhadi, Ali},
  booktitle={International conference on machine learning},
  pages={478--487},
  year={2016},
  organization={PMLR}
}

@inproceedings{DIMVC,
  title={Deep incomplete multi-view clustering via mining cluster complementarity},
  author={Xu, Jie and Li, Chao and Ren, Yazhou and Peng, Liang and Mo, Yujie and Shi, Xiaoshuang and Zhu, Xiaofeng},
  booktitle={Proceedings of the AAAI conference on artificial intelligence},
  volume={36},
  number={8},
  pages={8761--8769},
  year={2022}
}

@article{GP-MVC,
  title={Generative partial multi-view clustering with adaptive fusion and cycle consistency},
  author={Wang, Qianqian and Ding, Zhengming and Tao, Zhiqiang and Gao, Quanxue and Fu, Yun},
  journal={IEEE Transactions on Image Processing},
  volume={30},
  pages={1771--1783},
  year={2021},
  publisher={IEEE}
}

@inproceedings{DSMVC,
  title={Deep safe multi-view clustering: Reducing the risk of clustering performance degradation caused by view increase},
  author={Tang, Huayi and Liu, Yong},
  booktitle={Proceedings of the IEEE/CVF conference on computer vision and pattern recognition},
  pages={202--211},
  year={2022}
}

@inproceedings{CPSPAN,
  title={Deep incomplete multi-view clustering with cross-view partial sample and prototype alignment},
  author={Jin, Jiaqi and Wang, Siwei and Dong, Zhibin and Liu, Xinwang and Zhu, En},
  booktitle={Proceedings of the IEEE/CVF conference on computer vision and pattern recognition},
  pages={11600--11609},
  year={2023}
}

@article{SDMVC,
  title={Self-supervised discriminative feature learning for deep multi-view clustering},
  author={Xu, Jie and Ren, Yazhou and Tang, Huayi and Yang, Zhimeng and Pan, Lili and Yang, Yang and Pu, Xiaorong and Yu, Philip S and He, Lifang},
  journal={IEEE Transactions on Knowledge and Data Engineering},
  volume={35},
  number={7},
  pages={7470--7482},
  year={2022},
  publisher={IEEE}
}

@inproceedings{CoMVC,
  title={Reconsidering representation alignment for multi-view clustering},
  author={Trosten, Daniel J and Lokse, Sigurd and Jenssen, Robert and Kampffmeyer, Michael},
  booktitle={Proceedings of the IEEE/CVF conference on computer vision and pattern recognition},
  pages={1255--1265},
  year={2021}
}

@inproceedings{MVCAN,
  title={Investigating and mitigating the side effects of noisy views for self-supervised clustering algorithms in practical multi-view scenarios},
  author={Xu, Jie and Ren, Yazhou and Wang, Xiaolong and Feng, Lei and Zhang, Zheng and Niu, Gang and Zhu, Xiaofeng},
  booktitle={Proceedings of the IEEE/CVF conference on computer vision and pattern recognition},
  pages={22957--22966},
  year={2024}
}

@inproceedings{fuscmaf,
  title={scMAF: Single-Cell Multi-Omics Clustering via Adaptive Modality Fusion},
  author={Fu, Jun and Lu, Yiding and Yang, Ruohong and Li, Yunfan and Peng, Xi},
  booktitle={The Fortieth Annual Conference on Neural Information Processing Systems},
  year={2026}
}


\end{document}


\maketitle


\section{Datasets}

We conduct experiments on seven publicly available multi-view datasets,
whose statistics are summarized in Table~\ref{tab:dataset_statistics},
where $N$, $V$, and $k$ denote the numbers of samples, views, and
clusters, respectively. BDGP, DIGIT, COIL, and Amazon exhibit
relatively balanced information across views and are used to construct
the synthetically imbalanced datasets. BDGP contains paired visual and
textual representations of Drosophila embryos, while DIGIT consists of
paired handwritten-digit images from MNIST and USPS. COIL contains
object images captured from different viewing angles, and Amazon
represents product images through multiple image views.

We further evaluate LSVR on three real-world datasets with naturally
varying view informativeness. DHA contains RGB and depth features
extracted from human-action videos. RGB-D is derived from indoor RGB-D
scenes, but the benchmark used in our experiments represents each scene
using visual image features and an associated textual description.
NUS-WIDE represents web images using visual features and associated
tags. Together, these datasets cover diverse sample sizes, feature
dimensions, and multi-view scenarios.
\begin{table}[h]
	\centering
	\setlength{\tabcolsep}{3.8pt}
	\small
	\begin{tabular}{ccccc}
		\toprule
		Dataset & $N$ & $V$ & $k$ & Dimensions \\
		\midrule
		BDGP          & 2,500  & 2 & 5   & 1750 / 79 \\
		Amazon        & 4,790  & 3 & 10  & 3072 / 3072 /3072 \\
		COIL          & 720    & 3 & 10  & 1024 / 1024 / 1024 \\
		DIGIT         & 5,000  & 2 & 10  & 1024 / 1024 \\
		DHA           & 483    & 2 & 23  & 110 / 6144 \\
		RGB-D         & 1,449  & 2 & 13  & 2048 / 300 \\
		NUS-WIDE  & 9,000 & 2 & 10  & 4096 / 300 \\
		\bottomrule
	\end{tabular}
	\caption{Statistics of the datasets used in the supplementary experiments.}
	\label{tab:dataset_statistics}
\end{table}

\section{Additional Implementation Details}

\subsection{Network architecture.}
LSVR employs an independent fully connected autoencoder for each view.
For a view with input dimension $D_v$, the encoder architecture is
$D_v$--$500$--$500$--$2000$--$d_z$, and the decoder follows the
symmetric architecture
$d_z$--$2000$--$500$--$500$--$D_v$. Different views use independent
network parameters but share the same hidden-layer widths. For COIL and RGB-D, latent representations are normalized to unit
$\ell_2$ norm on a per-sample basis before graph construction,
while the original latent representations are retained for the
remaining datasets.

\subsection{View-Specific Graph Construction.}
Given the latent representations $Z^v$, we construct a directed
Gaussian-weighted KNN graph for each view:
\begin{equation}
A_{ij}^{v} =
\begin{cases}
\exp\left(-\frac{\|z_i^v-z_j^v\|_2^2}{2\sigma_v^2}\right),
& j\in\mathcal{N}_i^v,\ j\neq i,\\[4pt]
0, & \text{otherwise}.
\end{cases}
\end{equation}
Here, $\mathcal{N}_i^v$ denotes the neighborhood of sample $i$
identified using Euclidean distance with neighborhood size $k_g$.
The bandwidth $\sigma_v$ is set to the median of all strictly
positive KNN distances in view $v$, with a fallback value of 1
when no positive distance exists. Self-loops are removed, and
the affinity matrices are neither symmetrized nor row-normalized
before fusion.

\subsection{Parameter configurations.}
A common latent dimension of $d_z=10$ is used for BDGP, Amazon, COIL,
DHA, and NUS-WIDE. DIGIT and RGB-D use larger latent dimensions of $64$
and $32$, respectively: DIGIT contains richer cross-domain variations
between its paired handwritten-digit views, whereas RGB-D combines
heterogeneous visual and textual representations that require additional
capacity to preserve complementary information.

The graph neighborhood size and pseudo-neighborhood size are set to
$k_g=20$ and $k_p=10$ for Amazon, COIL, DIGIT, DHA, and RGB-D. BDGP
and NUS-WIDE instead use $k_g=200$ and $k_p=5$ to accommodate their
relatively dispersed or diverse neighborhood structures.

\subsection{Random seeds.}
All reported results for LSVR, the competing baselines, ablation
variants, and parameter sensitivity experiments are averaged over five
independent runs using random seeds $\{0,1,2,3,4\}$. The same set of
training seeds is used for all methods and variants to ensure that
their results are compared under consistent stochastic conditions.

\section{Additional Experimental Analysis}

\subsection{Parameter Sensitivity in Terms of NMI}

In addition to the ACC results reported in the main paper, we further
evaluate the parameter sensitivity of LSVR using NMI. As shown in
Fig.~\ref{fig:nmi_sensitivity}, experiments are conducted on BDGP and
DIGIT with $\rho=0.5$, together with the real-world DHA dataset. The
evaluated ranges are
$k_g\in\{10,20,30,40,50\}$,
$k_p\in\{5,10,15,20\}$,
$\alpha\in\{1.0,1.5,2.0,2.5,3.0\}$, and
$\beta\in\{0.05,0.10,0.15,0.20\}$.

The NMI results are broadly consistent with the ACC observations in the
main paper. DIGIT and DHA remain stable across all evaluated parameter
values, indicating that moderate changes in $k_p$, $\alpha$, and $\beta$
do not substantially alter the selected high-confidence relations or
the relative ordering of sample-specific view weights.

BDGP is more sensitive to $k_g$, as its relatively dispersed structure
may require a broader neighborhood to capture sufficient within-cluster
relations. Accordingly, its NMI generally improves as $k_g$ increases
within the evaluated range. Overall, LSVR is robust to most parameter
variations, while $k_g$ may require dataset-specific adjustment according
to the local data structure.

\begin{center}
	\includegraphics[width=\columnwidth]
	{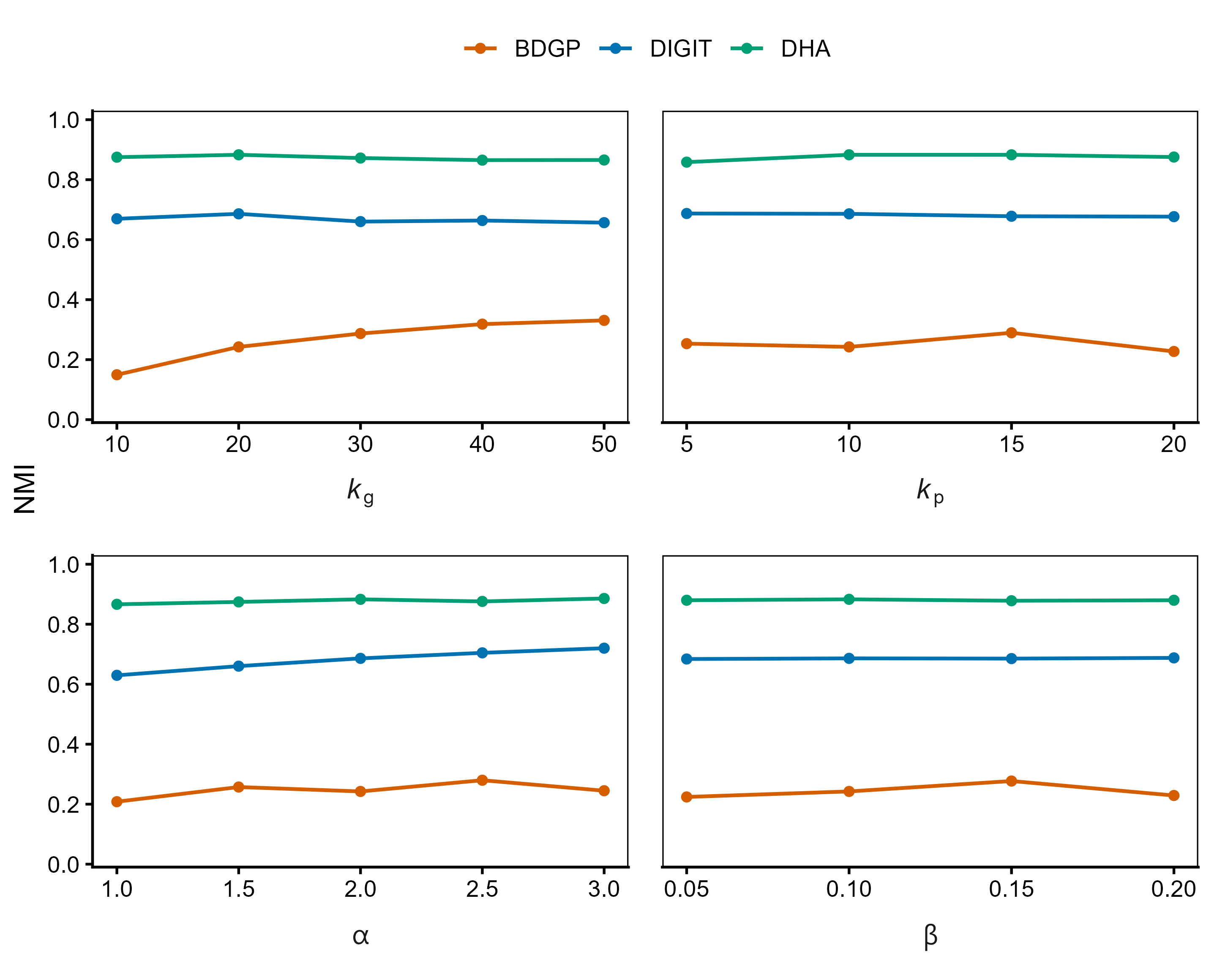}
	\captionof{figure}{Parameter sensitivity of LSVR in terms of NMI
		with respect to the graph neighborhood size $k_g$,
		pseudo-neighborhood size $k_p$, reliability exponent $\alpha$,
		and specificity coefficient $\beta$ on BDGP, DIGIT, and DHA.}
	\label{fig:nmi_sensitivity}
\end{center}

\subsection{Clean and Corrupted View Weight Distributions}

Due to space limitations, the main paper reports the weight
distributions on three representative datasets. Here, we provide the
corresponding results on COIL as an additional evaluation. As shown in
Fig.~\ref{fig:coil_weight_distribution}, clean views consistently
receive higher per-sample mean weights than corrupted views under all
evaluated corruption intensities. Moreover, the separation between the
two distributions becomes more evident as the corruption intensity
increases. Since each observation summarizes the view weights of an
individual sample after averaging across five independent runs, the
observed separation reflects consistent sample-level reliability
patterns rather than variation from a single run. This trend agrees
with the results reported on the three datasets in the main paper,
further demonstrating that LSVR systematically assigns lower weights
to unreliable views.

\begin{center}
	\includegraphics[width=\columnwidth]{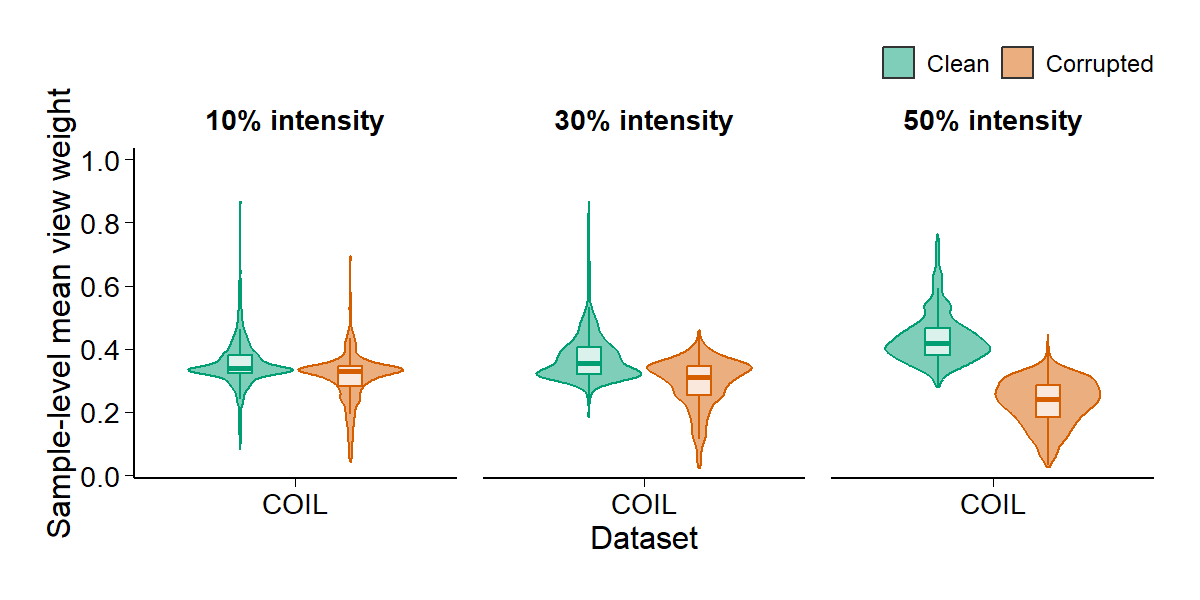}
	\captionof{figure}{Distributions of the per-sample mean view weights assigned to clean and corrupted views on COIL under different corruption intensities. For each sample-view pair, the learned weight is first averaged over five independent runs with seeds $0$--$4$; the resulting weights are then averaged separately over the clean and corrupted views of each sample.}
	\label{fig:coil_weight_distribution}
\end{center}
